\documentclass[conference]{IEEEtran}
\usepackage[T1]{fontenc}
\usepackage{times}
\usepackage{amsmath,amssymb,booktabs,array,graphicx}
\usepackage{dsfont}
\usepackage[numbers,sort&compress]{natbib}
\usepackage{xcolor}
\usepackage{colortbl,tabularx}
\usepackage{capt-of}
\usepackage{acronym}
\usepackage[bookmarks=true]{hyperref}
\hypersetup{
 colorlinks=true,
 linkcolor=magenta,
 filecolor=magenta,
 urlcolor=magenta,
 citecolor=magenta,
 pdftitle={Learning Decision-Aware Forward Dynamics with Path-Conditioned Risk for Humanoid Navigation},
 pdfauthor={Hanjun Kim, Dong-Guw Lee, Ayoung Kim}
}
\graphicspath{{arxiv_5p/figures/}}
\makeatletter\@secpenalty=0
\def\@IEEEdynamictitlevspace{\vspace{-2.38pt}}\makeatother

\begin{document}
\title{Learning Decision-Aware Forward~Dynamics with Path-Conditioned Risk for Humanoid Navigation\vspace{-8pt}}
\author{\IEEEauthorblockN{Hanjun Kim, Dong-Guw Lee, and Ayoung Kim}
\IEEEauthorblockA{Seoul National University\\
Project page: \href{https://humanoid-fdm.github.io}{\texttt{humanoid-fdm.github.io}}\quad
Code: \href{https://github.com/humanoid-fdm/humanoid-fdm}{\texttt{github.com/humanoid-fdm/humanoid-fdm}}}}
\maketitle

\begin{abstract}
Safe humanoid navigation on stairs and cluttered terrain requires anticipating how a walking policy responds to
commands. Learned forward dynamics models (FDMs) predict motion and failure risk, but accuracy on recorded
trajectories (rollouts) does not ensure reliable risk ranking among candidate commands from the same state. Near
humanoid locomotion limits, small state and contact variations can change the outcome of identical commands, and planners may
favor trajectories with underestimated risk. In this work, we present a decision-aware perceptive FDM for humanoid
navigation that predicts command-conditioned trajectories with collision and fall probabilities. We restore planner
states and re-execute plans and alternatives under shared perturbations, forming decision branches that expose
optimizer-induced risk underestimation and support planner-aware evaluation and training. We also sample terrain
geometry along each predicted path to refine failure forecasts for competing trajectories. Risk ranking accuracy on
decision branches correlates more strongly with navigation success at matched failure rates
($\rho=0.78$) than average precision on rollouts ($\rho=0.06$). In simulation, our
risk-aware model predictive path integral (MPPI) planner reaches 98.6\,\% of goals with 0.7\,\% failures
among walls and blocks. On a real Unitree G1, the FDM guides a blind locomotion policy over terrain it
cannot perceive.
More videos and code are available on our \href{https://humanoid-fdm.github.io}{project page}.
\end{abstract}

\vspace{-1pt}

\section{Introduction}
\label{sec:intro}

Humanoid navigation in human-centered environments demands more than finding a collision-free path. Passing through
a narrow doorway, negotiating stairs, or stepping off a platform depends on how the robot responds to each command.
Even on the same terrain, a blind walking policy may succeed under one command but fail under another,
particularly near its locomotion limits. Reliable navigation must therefore anticipate policy-dependent motion and
failure, beyond geometric terrain planning~\cite{calvert2022fast,mishra2024efficient} and kinematic footstep
feasibility~\cite{kim2026gcs,wang2026cassr}.

\begin{figure}[t]
  \centering
  \setlength{\abovecaptionskip}{1pt}%
  \includegraphics[width=\columnwidth]{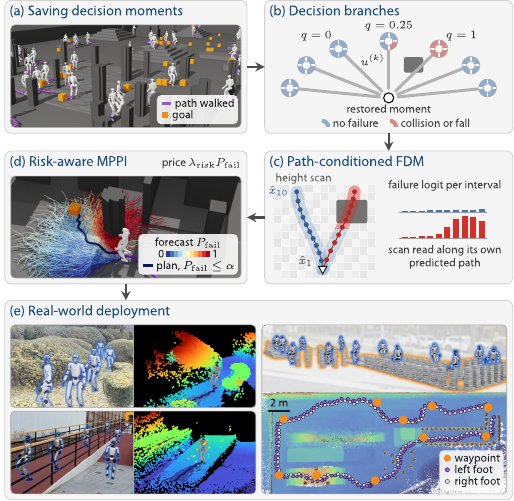}
  \caption{Our method and its deployment. (a)~In simulation, decision moments are saved as humanoids navigate complex
  environments. (b)~Each decision moment is restored to re-run every candidate command sequence $u^{(k)}$ open loop
  under shared perturbations, and the share that collides or falls, $q$, labels it for training and scoring.
  (c)~The FDM reads the scan along each candidate's predicted path, and failure logits rise at obstacles. (d)~MPPI plans
  with the forecast risk. (e)~Real-world deployment: forest and slope runs with planned paths, and a block course with its
  elevation map, waypoints and footsteps.}
  \label{fig:robot}
  \vspace{-14.1pt}%
\end{figure}

Recent humanoid navigation addresses these challenges through stability-aware
traversability~\cite{yoon2026statenav}, learned dynamics for safe control~\cite{kim2024koopman,yang2025shield}, and
reduced-order navigation policies~\cite{compton2026romnav}. While these approaches account for robot dynamics and
stability, jointly forecasting command-conditioned motion and the associated probabilities of collision and fall
remains an open challenge. In quadruped navigation, learned forward dynamics models (FDMs) have enabled informed
trajectory sampling and perceptive model predictive path integral (MPPI)~\cite{williams2017information} planning by forecasting
motion and failure risk~\cite{kim2022learning,roth2025learned}. However, extending FDMs to humanoid navigation
requires addressing not only the accuracy of failure forecasts but also their reliability in the planner's decisions.

Near humanoid locomotion limits, small variations in robot state and contact can change the outcome of identical
commands. Planners favoring low predicted costs may exploit underestimated failure risks even when forecasts are
calibrated on average, known as the optimizer's curse~\cite{smith2006optimizer}. Reliable planning therefore requires ranking
alternative commands from the same decision state, which rollout-level evaluation does not assess.
Moreover, shared terrain encodings may obscure the local geometry that distinguishes safe trajectories from hazardous
ones. These observations motivate three hypotheses about learned failure forecasts at the planner's decision states:
\textbf{(H1)} Rollout-calibrated baseline forecasters underestimate the risks of planner-selected commands, which fail
more often than alternatives with similar predicted risks.
\textbf{(H2)} Across forecasters, within-state risk ranking correlates more strongly with navigation success at
matched empirical failure rates than rollout average precision.
\textbf{(H3)} Conditioning failure forecasts on terrain along each candidate's predicted path improves within-state
risk ranking, reduces collisions, and increases closed-loop success under identical planning settings.

To investigate these hypotheses, we propose a decision-aware, path-conditioned forward dynamics model for safe
humanoid navigation. We restore planner decision states in simulation and re-execute selected and alternative command
sequences under shared perturbations, forming decision branches that reveal risk underestimation and support
decision-level evaluation and training. We further augment the FDM with terrain features sampled along its own
predicted trajectories to improve collision and fall forecasts for competing commands. As shown in
Fig.~\ref{fig:robot}, these forecasts guide risk-aware MPPI planning over the stair-capable blind locomotion
policy, enabling the robot to navigate challenging terrain that the policy itself cannot perceive. We validate our
hypotheses and integrated framework through extensive simulation and real-world experiments on a Unitree G1. Our
main contributions are:\looseness=-1
\begin{itemize}\setlength{\itemsep}{0pt}
\item We introduce decision branches for planner-aware evaluation and training, revealing that commands selected by
  baseline planners can fail up to 6.4 times more often than forecast, even against alternatives with the same forecasts.
\item We demonstrate that decision-level failure-risk ranking correlates more strongly with matched-risk navigation
  success than rollout average precision, thus offering a cheap model-selection criterion for learned-risk planners.
\item We present path-conditioned failure terms that improve within-state risk ranking, reduce collisions, and
  increase closed-loop success under identical planning settings.
\item We validate our perceptive FDM for humanoid navigation with a blind locomotion policy in simulation and in
  challenging real-world environments on a Unitree G1.
\end{itemize}

\begin{figure*}[t]
  \centering
  \setlength{\abovecaptionskip}{-3pt}%
  \includegraphics[width=\textwidth]{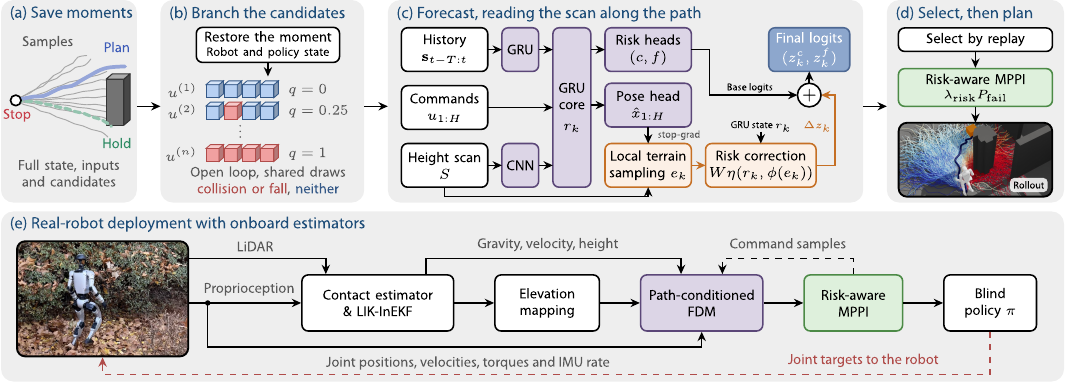}%
  \caption{Overview. (a)~Save full decision states, inputs and candidates. (b)~Branch candidates under four shared draws. (c)~Read terrain along their predicted paths to correct failure logits. Train on rollout, planner and branch windows. (d)~Select models by planner replay. (e)~Supply inputs with onboard estimators.}
  \label{fig:overview}
  \vspace{-13.4pt}%
\end{figure*}

\section{Method}
\label{sec:approach}
\flushbottom

\subsection{Forward Dynamics Model}
\label{sec:fdm}

The robot walks with a blind policy that tracks
velocity commands $u=(v_x,v_y,\omega_z)$. The FDM reads a proprioceptive history $\mathbf s_{t-T:t}$ and a
robot-centred height scan $S$ (Fig.~\ref{fig:overview}). As in~\cite{roth2025learned}, GRU and CNN encoders
summarize them, and a GRU core rolls a command sequence $\mathbf u=(u_1,\dots,u_H)$ forward,
each command held for an interval $\Delta t$.
From the core's state $r_k$, heads predict the pose $\hat x_k$ at the end of interval $k$, its variance
$\Sigma_k$, and failure logits $z^h_k$ of a collision ($h=c$) and a fall ($h=f$) in interval $k$, failures with different causes that one collision label~\cite{kim2022learning,roth2025learned} merges, with probabilities
$\sigma(z^h_k)$ ($\sigma$ the sigmoid). Training minimizes the Gaussian negative log-likelihood (NLL) of the
reached poses $x_k$, which, unlike the MSE of earlier predictive models~\cite{kahn2021badgr,kim2022learning,roth2025learned}, learns their scatter, so noisy intervals do not dominate, and the binary cross-entropy (BCE) of the failure labels $y^h_k\in\{0,1\}$,
\begin{equation}
\mathcal L=\sum\nolimits_{k}\Bigl[\mathrm{NLL}\bigl(x_k;\hat x_k,\Sigma_k\bigr)
 +\sum\nolimits_{h}\mathrm{BCE}\bigl(y^h_k,\sigma(z^h_k)\bigr)\Bigr],
\label{eq:loss}
\end{equation}
over the observed intervals, none after a terminal collision or fall. With the horizon's probability of failure
$h$, $P_h=1-\prod_{k=1}^{H}(1-\sigma(z^h_k))$, the calibrated probability of failure is
\setlength{\abovedisplayskip}{5.75pt plus 4pt minus 2pt}%
\setlength{\belowdisplayskip}{5.75pt plus 4pt minus 2pt}%
\begin{equation}
P_{\mathrm{fail}} = 1-\prod\nolimits_{h}\bigl(1-\sigma\bigl(a_h\,\sigma^{-1}(P_h)+b_h\bigr)\bigr),
\label{eq:pfail}
\end{equation}
with Platt maps $(a_h,b_h)$~\cite{platt2000probabilistic} fitted on validation rollouts.

\subsection{Path Planning}
\label{sec:planner}

Model predictive path integral (MPPI) samples $N$ command sequences around its
previous plan, weighs each by the cost
\begin{equation}
J = \lambda_{\mathrm{route}}\,d + \lambda_{\mathrm{risk}} P_{\mathrm{fail}} + \lambda_{\mathrm{breach}}\bigl(\beta + \sum\nolimits_{j\in\mathcal V}\beta^{j}/\delta_j\bigr).
\label{eq:cost}
\end{equation}
Here $d$ is the remaining route distance at the end of the future path predicted by a pose model,
$\beta=\mathds{1}[P_{\mathrm{fail}}>\alpha]$ indicates a violation of the risk bound $\alpha$, and
$\lambda_{\mathrm{route}}$, $\lambda_{\mathrm{risk}}$ (the price of risk) and $\lambda_{\mathrm{breach}}$ are the corresponding cost weights. The sum
adds the breach penalties of the two samples $\mathcal V$ with the nearest predicted paths, divided by their
distances $\delta_j$~\cite{roth2025learned}, so that a sample next to infeasible ones looks worse. Our planner uses the
calibrated probability of either failure as a continuous cost and as a safety bound, whereas previous planners sum
collision probabilities~\cite{kahn2021badgr} or penalize only bound violations~\cite{roth2025learned}. Unlike a global path around all known
obstacles that the FDM tracks~\cite{kim2022learning}, the route is planned on a map of the walls only, which leaves
steps and blocks to the forecaster, and $d$ measures progress along it, not closeness. If the plan exceeds $\alpha$, the
robot stops, and MPPI then restarts from the current command.

\subsection{Decision Branches}
\label{sec:branches}

Every replanning step is a decision moment $m$. We save the moments whose
planned path meets a ground-height change within the horizon, and a sample of the rest. A moment holds the full
state of the robot and its policy, the forecaster's inputs and $K$ candidates: the executed plan, stopping, holding
the current command, and $K-3$ samples from the planner's distribution. We restore each moment and run every
candidate $i$ open loop for the horizon $R$ times, each time perturbing the restored root velocity by small uniform draws, which a moment's candidates share, common random numbers~\cite{ng2000pegasus}.
The failure share $q_{mi}$ estimates the probability $\pi_{mi}$ of candidate $i$ failing within the open-loop
horizon from decision moment $m$ under the specified perturbation distribution. Shared random draws enable paired
comparisons of competing commands from the same state.
We score
forecasts $p$ against these shares in three ways. (i)~The \emph{excess} Brier score $(p-q)^2-q(1-q)/(R-1)$ is
unbiased for $(p-\pi)^2$, its correction removing the noise of $R$ draws for any $p$.
(ii)~The \emph{ranking} is the fraction of a moment's candidate pairs with unequal failure shares
that the forecast orders correctly, ties counting as wrong. (iii)~The \emph{replay} records the route progress and failures of the candidate that, for each price
$\lambda'_{\mathrm{risk}}$, minimizes $d+\lambda'_{\mathrm{risk}} p+\lambda'_{\mathrm{breach}}\mathds{1}[p>\alpha]$, the cost~\eqref{eq:cost} divided by $\lambda_{\mathrm{route}}$ without its neighbour term.

\subsection{Path-Conditioned Failure Terms}
\label{sec:method}

Since the core rolls every candidate forward from one summary of the inputs, the forecaster orders nearby
candidates by collision less reliably than a clearance check (Sec.~\ref{sec:ablation}). We therefore add path terms that read the scan
along the forecaster's own predicted path.
In each interval $k$, the scan is read at points $\mathcal P_k$ placed around the predicted path in a fixed pattern
turned with its heading, and $e_k=S(\mathcal P_k)-z_0$ holds their heights above the robot's ground. Networks $\phi$
and $\eta$ encode $e_k$ and, with $r_k$, correct the collision and fall logits,
\begin{equation}
(z^c_k,z^f_k) \leftarrow (z^c_k,z^f_k) + W\,\eta\bigl(r_k,\phi(e_k)\bigr).
\label{eq:path}
\end{equation}
$W$ maps $\eta$'s output to the two corrections and starts at zero, leaving the trained forecaster unchanged at
first. The predicted path gets no gradient, so the terms read it but do not move it.

\subsection{Training and Selection}
\label{sec:training}

A training window is a history, a scan, a command sequence and
what followed, cut alike from random-command episodes, planner episodes or restored branch runs.
We start from an FDM trained on random-command episodes with class weights that offset the rarity of failures,
then fine-tuned on planner episodes, as in~\cite{roth2025learned}, and on step-edge walks. With Platt maps, it is the
baseline Cal.\ risk+ (Sec.~\ref{sec:protocol}). We lower each failure head's bias by the log of its class weight and
then train the network by the plain likelihood~\eqref{eq:loss}. The unweighted loss keeps the outputs probabilities.
We keep the moving-average weights with the lowest event log loss on validation windows. A second round adds
branches from this model's own planner at $\alpha/\lambda_{\mathrm{risk}}$ of 0.5/100 and 0.9/50 on the training
terrains and retrains it.

\raggedbottom%
\subsection{State Estimation and Terrain Mapping}
\label{sec:real}

The robot runs the same models and planner (Fig.~\ref{fig:overview}e).
To bound the
drift of inertial-kinematic invariant EKFs~\cite{hartley2020contact}, we propose a tightly coupled
\mbox{LiDAR-inertial-kinematic} invariant EKF, registering every LiDAR point to its map inside the filter.
Unlike error-state
LiDAR-inertial-kinematic odometry~\cite{zhao2024liko,hrkilo}, its error dynamics depend on the estimate only through
the IMU biases, so it converges from large initial errors. It
gives a pose at every IMU sample and applies a late scan at its own time by replaying the
IMU and kinematics since. Details of the filter will be given in the appendix. The history comes from these estimates and the scan from the robot's LiDAR elevation map~\cite{miki2022elevation}, built at the
filter's pose. In simulation, the history comes from simulator states, noised in training only, and the scan from
this map's emulation tuned on a real-G1 recording.

\section{Experiments}
\label{sec:results}

\subsection{Setup}
\label{sec:setup}

We evaluate our framework on a Unitree G1 in Isaac Lab~\cite{mittal2023orbit} simulation and in real-world
environments, with the same blind locomotion policy in both. It feeds a \mbox{10-frame} proprioceptive history to a context-aided estimator network~\cite{nahrendra2023dreamwaq} and was trained with symmetry augmentation~\cite{seo2025learning} on terrain with stairs and slopes.
In simulation, stair terrain holds stairs and platforms near the policy's limit, and
mixed terrain holds walls, doors, mazes, pillars, ramps and stairs. Separate terrains serve
for training, validation and tuning. We test on four sets of unseen terrains: the \emph{Standard} set of stair
and mixed terrain, \emph{Walls\&Blocks} with 0.35-0.45\,m blocks to step off, \emph{Cluttered} scenes and
\emph{Climbing} onto 0.25-0.40\,m blocks. A trial succeeds within 0.5\,m of a goal 3-5\,m away and at its
level, fails on a collision or a fall, and times out after 40\,s. The FDM forecasts $H=10$ intervals of
$\Delta t=0.5$\,s, MPPI runs two iterations of $N=1024$ samples, and branches keep $K=12$ candidates under
$R=4$ draws.
On the robot, the FDM runs on the G1's NVIDIA Jetson Orin NX, the planner at 7\,Hz with 25.7\,ms of inference per iteration, and \mbox{LIK-InEKF}, elevation mapping and the locomotion policy at 200, 10 and 50\,Hz. Policy training and further experimental details will be given in the appendix.%

\subsection{Baselines and Protocol}
\label{sec:protocol}

All planners share MPPI, the pose model and the route.
\emph{Geometric} treats edges above a step
height as obstacles, \emph{Geometric (up/down)} with separate limits up and down. \emph{Interval
risk} bounds the largest per-interval risk~\cite{roth2025learned} and \emph{Horizon risk} the probability
of failing within the horizon, both on the class-weighted FDM of~\cite{roth2025learned} tuned on
planner windows and step-edge walks. \emph{Cal.\ risk} and \emph{Cal.\ risk+} add
Platt maps to this FDM before and after fine-tuning, \emph{branch maps} and \emph{plan maps} refit
Cal.\ risk+'s on its validation branches, of all candidates and of the executed plans only.
A $2\times2$ ablation crosses branch training with path terms: cell~A has neither, B branch
training, C path terms and D both, and \emph{Ensemble}
takes the largest calibrated probability of three seeds of cell~A. The
\emph{hybrid} forecasts falls with Cal.\ risk+ and collisions with a calibrated clearance of the pose
model's path from map cells over 0.4\,m, and \emph{ours} is cell~D after a second round.
Each planner was tuned over about ten settings of $\alpha$ and $\lambda_{\mathrm{risk}}$, or of the step height for Geometric, on the tuning terrains, keeping its most successful setting within the budget of 5\,\% collisions and falls and 1.5\,\% falls, or else the one with the fewest failures. Intervals bootstrap 8\,m tiles, and tests are Holm-adjusted~\cite{holm1979simple}.

\begin{figure}[t]
  \centering
  \includegraphics[width=\columnwidth]{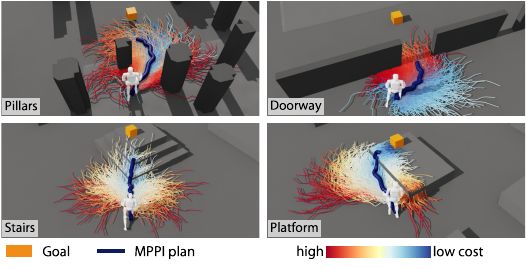}%
  \vspace{-14pt}%
  \caption{Ours in four held-out scenes, showing the 1024 sampled 5\,s paths.}%
  \label{fig:rewards}
  \vspace{-6pt}%
\end{figure}
\begin{figure}[t]
  \centering
  {%
  \captionof{table}{Closed-loop navigation on the four test sets.}
  \label{tab:budget}
  \vskip-\prevdepth
  \vspace{-3pt}%
  \scriptsize
  \renewcommand{\arraystretch}{0.95}\setlength{\tabcolsep}{1.5pt}
\definecolor{OursBetter}{HTML}{EDE3F3}%
\begin{tabularx}{\columnwidth}{@{}lc*{8}{>{\centering\arraybackslash}X}@{}}
\toprule
 & Setting & \multicolumn{2}{c}{\makebox[0pt]{Walls\&Blocks}} & \multicolumn{2}{c}{Cluttered} & \multicolumn{2}{c}{Standard} & \multicolumn{2}{c}{Climbing} \\
\cmidrule(lr){3-4}\cmidrule(lr){5-6}\cmidrule(lr){7-8}\cmidrule(lr){9-10}
Planner & ($\alpha/\lambda_{\mathrm{risk}}$) & Succ. & Fail. & Succ. & Fail. & Succ. & Fail. & Succ. & Fail. \\
\midrule
Ours & 0.5/40 & 98.6 & 0.7 & 97.7 & 0.2 & 93.0 & 1.6 & 80.8 & 5.1 \\
Cal.\ risk+ & 0.5/200 & \cellcolor{OursBetter}95.0 & 1.4 & \cellcolor{OursBetter}88.5 & \cellcolor{OursBetter}1.8 & \cellcolor{OursBetter}88.7 & 2.3 & \cellcolor{OursBetter}69.7 & 2.9 \\
\quad branch maps & 0.5/150 & \cellcolor{OursBetter}95.6 & 0.5 & \cellcolor{OursBetter}82.2 & 0.5 & \cellcolor{OursBetter}87.2 & 1.7 & \cellcolor{OursBetter}68.8 & 2.3 \\
\quad plan maps & 0.5/75 & \cellcolor{OursBetter}95.6 & 0.8 & \cellcolor{OursBetter}83.9 & 0.7 & \cellcolor{OursBetter}89.0 & 1.4 & \cellcolor{OursBetter}70.5 & 3.0 \\
Cal.\ risk & 0.5/300 & \cellcolor{OursBetter}95.2 & 1.2 & \cellcolor{OursBetter}85.5 & \cellcolor{OursBetter}1.7 & \cellcolor{OursBetter}88.0 & 1.4 & \cellcolor{OursBetter}70.1 & 2.1 \\
Ensemble & 0.5/150 & \cellcolor{OursBetter}94.5 & 1.2 & \cellcolor{OursBetter}87.5 & \cellcolor{OursBetter}2.0 & \cellcolor{OursBetter}86.9 & 1.1 & \cellcolor{OursBetter}57.1 & 1.6 \\
Hybrid & 0.5/75 & 98.2 & 0.9 & \cellcolor{OursBetter}91.8 & \cellcolor{OursBetter}5.3 & \cellcolor{OursBetter}86.7 & \cellcolor{OursBetter}3.8 & 81.3 & 4.8 \\
Horizon risk & 0.5/1000 & \cellcolor{OursBetter}94.2 & 1.6 & \cellcolor{OursBetter}88.8 & \cellcolor{OursBetter}3.1 & \cellcolor{OursBetter}89.4 & 2.5 & 79.5 & 3.1 \\
Interval risk & 0.5/1000 & \cellcolor{OursBetter}92.8 & \cellcolor{OursBetter}3.1 & \cellcolor{OursBetter}89.1 & \cellcolor{OursBetter}5.6 & \cellcolor{OursBetter}90.1 & \cellcolor{OursBetter}4.2 & 80.4 & 5.0 \\
Geometric & 0.40$^\ddagger$ & \cellcolor{OursBetter}83.3 & 1.2 & \cellcolor{OursBetter}89.8 & \cellcolor{OursBetter}1.5 & \cellcolor{OursBetter}85.4 & 2.9 & 83.1 & \cellcolor{OursBetter}8.2 \\
Geom.\ (up/down) & 0.35/0.45$^\ddagger$ & 97.3 & \cellcolor{OursBetter}1.8 & \cellcolor{OursBetter}93.6 & \cellcolor{OursBetter}5.4 & \cellcolor{OursBetter}88.5 & 3.0 & \cellcolor{OursBetter}64.7 & 1.1 \\
\bottomrule
\end{tabularx}

  \par\vspace{-1pt}\raggedright
  Succ.\ and Fail.\ (collisions and falls) in \%, each planner at tuned settings. Shaded: ours significantly better (paired randomization tests within tiles, Holm).
  $^\ddagger$: step heights in m.\par%
  }\par%
  \vspace{4pt}%
  \includegraphics[width=\columnwidth]{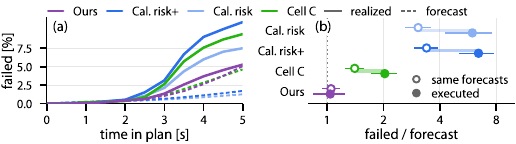}%
  \vspace{-10.5pt}%
  \caption{(a)~Failures realized and forecast over the horizon. (b) ~Failures over forecast for the executed plans and for alternatives with the same forecasts.}
  \label{fig:calibration}
  \vspace{-13.2pt}%
\end{figure}
\begin{figure}[t]
  \centering
  \includegraphics{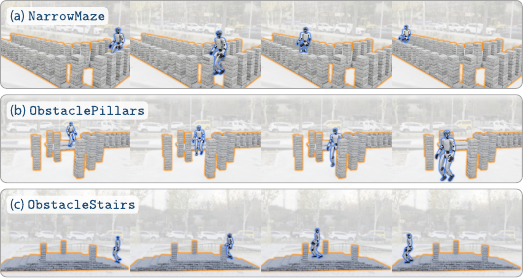}%
  \vspace{-8pt}%
  \caption{Real-robot navigation in three outdoor environments (a)-(c).}%
  \label{fig:realnav}
  \vspace{-2.4pt}%
  \captionof{table}{Real-robot navigation outdoors, \% of 10 trials (best shaded).}
  \label{tab:realout}
  \vskip-\prevdepth%
  \vspace{-3pt}%
  \footnotesize
  \definecolor{TableBest}{HTML}{E2EFDA}%
\begingroup
\scriptsize\setlength{\tabcolsep}{0.0pt}
\begin{tabularx}{\columnwidth}{@{}l@{\hspace{3pt}}*{4}{>{\centering\arraybackslash}X}@{\hspace{3pt}}*{4}{>{\centering\arraybackslash}X}@{\hspace{3pt}}*{4}{>{\centering\arraybackslash}X}@{}}
\toprule
 & \multicolumn{4}{c}{\texttt{NarrowMaze}} & \multicolumn{4}{c}{\texttt{ObstaclePillars}} & \multicolumn{4}{c}{\texttt{ObstacleStairs}} \\
\cmidrule(lr){2-5}\cmidrule(lr){6-9}\cmidrule(lr){10-13}
Planner & Succ. & Coll. & Fall & T/O & Succ. & Coll. & Fall & T/O & Succ. & Coll. & Fall & T/O \\
\midrule
Ours & \cellcolor{TableBest}80 & 10 & \cellcolor{TableBest}0 & \cellcolor{TableBest}10 & \cellcolor{TableBest}100 & \cellcolor{TableBest}0 & \cellcolor{TableBest}0 & \cellcolor{TableBest}0 & \cellcolor{TableBest}100 & \cellcolor{TableBest}0 & \cellcolor{TableBest}0 & \cellcolor{TableBest}0 \\
Cal. risk+ & 30 & 10 & \cellcolor{TableBest}0 & 60 & 50 & 50 & \cellcolor{TableBest}0 & \cellcolor{TableBest}0 & 0 & 60 & 40 & \cellcolor{TableBest}0 \\
Hybrid & \cellcolor{TableBest}80 & 10 & \cellcolor{TableBest}0 & \cellcolor{TableBest}10 & \cellcolor{TableBest}100 & \cellcolor{TableBest}0 & \cellcolor{TableBest}0 & \cellcolor{TableBest}0 & 80 & 10 & 10 & \cellcolor{TableBest}0 \\
Geometric & 0 & \cellcolor{TableBest}0 & \cellcolor{TableBest}0 & 100 & 90 & \cellcolor{TableBest}0 & \cellcolor{TableBest}0 & 10 & \cellcolor{TableBest}100 & \cellcolor{TableBest}0 & \cellcolor{TableBest}0 & \cellcolor{TableBest}0 \\
\bottomrule
\end{tabularx}
\endgroup

  \vspace{-3.2pt}%
  \captionof{table}{Real-robot navigation indoors, \% of 10 trials.}%
  \label{tab:real}
  \vskip-\prevdepth%
  \vspace{-3pt}%
  \definecolor{TableBest}{HTML}{E2EFDA}%
\begingroup
\scriptsize\setlength{\tabcolsep}{0.0pt}
\begin{tabularx}{\columnwidth}{@{}l@{\hspace{3pt}}*{4}{>{\centering\arraybackslash}X}@{\hspace{3pt}}*{4}{>{\centering\arraybackslash}X}@{\hspace{3pt}}*{4}{>{\centering\arraybackslash}X}@{}}
\toprule
 & \multicolumn{4}{c}{\texttt{Corridor}} & \multicolumn{4}{c}{\texttt{ObstacleLowStep}} & \multicolumn{4}{c}{\texttt{NarrowStairs}} \\
\cmidrule(lr){2-5}\cmidrule(lr){6-9}\cmidrule(lr){10-13}
Planner & Succ. & Coll. & Fall & T/O & Succ. & Coll. & Fall & T/O & Succ. & Coll. & Fall & T/O \\
\midrule
Ours & \cellcolor{TableBest}100 & \cellcolor{TableBest}0 & \cellcolor{TableBest}0 & \cellcolor{TableBest}0 & \cellcolor{TableBest}90 & \cellcolor{TableBest}10 & \cellcolor{TableBest}0 & \cellcolor{TableBest}0 & \cellcolor{TableBest}100 & \cellcolor{TableBest}0 & \cellcolor{TableBest}0 & \cellcolor{TableBest}0 \\
Cal. risk+ & 60 & 40 & \cellcolor{TableBest}0 & \cellcolor{TableBest}0 & 50 & 50 & \cellcolor{TableBest}0 & \cellcolor{TableBest}0 & 30 & 60 & 10 & \cellcolor{TableBest}0 \\
Hybrid & \cellcolor{TableBest}100 & \cellcolor{TableBest}0 & \cellcolor{TableBest}0 & \cellcolor{TableBest}0 & 80 & 20 & \cellcolor{TableBest}0 & \cellcolor{TableBest}0 & 70 & 30 & \cellcolor{TableBest}0 & \cellcolor{TableBest}0 \\
Geometric & \cellcolor{TableBest}100 & \cellcolor{TableBest}0 & \cellcolor{TableBest}0 & \cellcolor{TableBest}0 & 50 & 50 & \cellcolor{TableBest}0 & \cellcolor{TableBest}0 & 10 & 50 & \cellcolor{TableBest}0 & 40 \\
\bottomrule
\end{tabularx}
\endgroup

  \vspace{-5.7pt}%
\end{figure}
\begin{figure}[t]
  \centering
  {%
  \captionof{table}{Rank correlation of offline scores with closed-loop success.}
  \label{tab:validity}
  \vskip-\prevdepth%
  \vspace{-3pt}%
  {\scriptsize
  \definecolor{TableBest}{HTML}{E2EFDA}%
\renewcommand{\arraystretch}{0.95}\setlength{\tabcolsep}{0pt}
\begin{tabularx}{\columnwidth}{@{}l@{\hspace{3pt}}*{6}{>{\centering\arraybackslash}X}@{}}
\toprule
 & \multicolumn{2}{c}{Rollout} & Mean & \multicolumn{3}{c}{Branch (ours)} \\
\cmidrule(lr){2-3}\cmidrule(lr){5-7}
Outcome & Brier & AP & forecast & Excess & Ranking & Replay \\
\midrule
Matched risk & 0.62 & 0.06 & 0.55 & 0.73 & \cellcolor{TableBest}0.78 & 0.68 \\
Tuned, Standard & 0.56 & 0.01 & 0.65 & 0.80 & \cellcolor{TableBest}0.82 & \cellcolor{TableBest}0.82 \\
Tuned, Walls\&Blocks & 0.63 & 0.10 & 0.70 & \cellcolor{TableBest}0.85 & 0.83 & 0.84 \\
\bottomrule
\end{tabularx}
}
  }\par%
  \vspace{5.2pt}
  \includegraphics[width=\columnwidth]{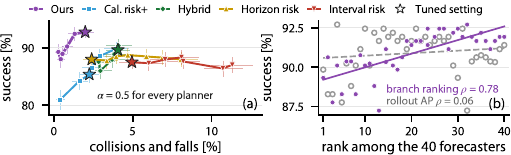}%
  \vspace{-7.9pt}%
  \caption{(a)~Success against collisions and falls (\%) over $\lambda_{\mathrm{risk}}$, pooled over the four test
  sets of Table~\ref{tab:budget}, with their 95\,\% intervals.
  (b)~Success at matched risk of Table~\ref{tab:validity}'s 40 forecasters against their rank under
  each offline score.}
  \label{fig:frontiers}
  \vspace{-12.7pt}%
\end{figure}

\subsection{What Decision Branches Show (H1)}
\label{sec:findings}

We test H1 on 5\,s open-loop branches (Fig.~\ref{fig:calibration}). The executed plans of Cal.\ risk, Cal.\ risk+ and cell~C failed 2.0 to 6.4 times as often as forecast, and those of ours as often as forecast.
For those three, this splits into a shift from calibration rollouts to the planner's states, as alternatives with the same forecasts also failed more often, and a selection effect, as the executed plans failed 1.4-1.9 times as often as those alternatives (Fig.~\ref{fig:calibration}b), which MPPI's averaging softened rather than caused. Ours showed neither, with ratios of 1.1 and 1.0 whose intervals include 1.
Both effects and our ranking lead held with another policy~\cite{g1dwaq2026}, with halved or doubled root-velocity draws, and with added pose shifts (up to 2\,cm, $1^\circ$), command delays (up to 0.1\,s) or changes in friction, torso payload and joint gains.

\subsection{Do Branch Scores Predict Closed Loop? (H2)}
\label{sec:validity}

\begin{table}[t]
  \centering
  \caption{Ablation of branch training and path terms.}%
  \label{tab:twobytwo}
  \vskip-\prevdepth%
  \vspace{-3pt}%
  \footnotesize
  \renewcommand{\arraystretch}{0.92}\setlength{\tabcolsep}{1.5pt}
\begin{tabularx}{\columnwidth}{@{}l>{\hsize=0.72\hsize\linewidth=\hsize\centering\arraybackslash}X>{\hsize=0.62\hsize\linewidth=\hsize\centering\arraybackslash}X>{\hsize=0.54\hsize\linewidth=\hsize\centering\arraybackslash}X>{\hsize=0.88\hsize\linewidth=\hsize\centering\arraybackslash}X>{\hsize=1.92\hsize\linewidth=\hsize\centering\arraybackslash}X>{\hsize=0.78\hsize\linewidth=\hsize\centering\arraybackslash}X>{\hsize=1.54\hsize\linewidth=\hsize\centering\arraybackslash}X@{}}
\toprule
 & \multicolumn{3}{c}{Closed loop [\%]} & Rollout & \multicolumn{3}{c}{Branch (test moments)} \\
\cmidrule(lr){2-4}\cmidrule(lr){5-5}\cmidrule(l){6-8}
Cell & Succ. & Coll. & Fall & AP\,$\uparrow$ & Excess [$10^{-3}$]\,$\downarrow$ & Rank\,$\uparrow$ & Replay [m]\,$\uparrow$ \\
\midrule
A & 88.3 & 2.5 & 2.2 & 0.704 & 52.8 & 0.802 & 1.68 \\
B & 89.9 & 2.3 & 1.9 & 0.701 & 44.1 & 0.824 & 1.75 \\
C & 91.4 & 0.3 & 2.1 & 0.720 & 36.4 & 0.850 & 1.79 \\
D & 92.1 & 0.3 & 1.4 & 0.710 & 32.1 & 0.868 & 1.83 \\
\midrule
Ours & 92.0 & 0.3 & 1.5 & 0.712 & 31.1 & 0.869 & 1.83 \\
Cal.\ risk+ & 90.1 & 1.8 & 2.7 & 0.802 & 54.8 & 0.803 & 1.65 \\
\bottomrule
\end{tabularx}

  \par\vspace{-1pt}\raggedright\scriptsize
  A separate batch of 2,304 trials per planner on the standard terrains, cells with three seeds each, all at
  $\alpha/\lambda_{\mathrm{risk}}=0.5/40$. Replay: progress at 5\,\% failures.
  \par\vspace{-13.3pt}%
\end{table}

On the branches of 1,765 validation moments, rollout average precision (AP)
ranks Cal.\ risk+ above ours (0.80 against 0.71), but the branch ranking ranks ours above
it (0.88 against 0.82), as closed loop does in every test set. A branch score
takes about 2\,s on a CPU, while closed loop takes about 32\,min of simulation per forecaster.
Since both scores look only at orderings, we compared them with success at matched risk, each planner's success at 5\,\% collisions and falls, interpolated over its settings (Table~\ref{tab:validity}, Fig.~\ref{fig:frontiers}b).
The 40 calibrated forecasters span seeds and versions of ours and of
Cal.\ risk, cells A-D, one-part variants of our recipe and various single-design recipes. Success at matched risk
correlated with the branch ranking at Spearman's $\rho$~\cite{spearman1904proof} of 0.78 (95\,\% interval 0.51 to 0.85) and with rollout AP at
0.06 (95\,\% interval \ensuremath{-}0.38 to 0.53).
Resampling the 29 \mbox{lineages}, each a recipe's seeds and versions, the gap of 0.72 (95\,\% interval 0.19 to 1.12) was significant.
It held with branch training fixed, at states unused in training, and under added pose, delay and dynamics
perturbations or 32 draws per candidate instead of 4, with gaps of 0.73 to 0.75 and the 40 forecasters in nearly
the same order ($\rho$ of 0.97 to 0.98).
For another policy~\cite{g1dwaq2026}, 40 forecasters also gave branch ranking 0.79 and rollout AP \ensuremath{-}0.11.
On success at each tuned setting with fresh trials, the branch ranking's correlation was
above rollout AP's by 0.81 and 0.73 on the Standard and Walls\&Blocks sets, both significant
(Table~\ref{tab:validity}).%

\subsection{What Path Terms Change (H3)}

\label{sec:ablation}

We assess H3 with the $2\times2$ ablation (Table~\ref{tab:twobytwo}). Path terms
alone raised the branch ranking from 0.802 to 0.850, more than branch training, to
0.824, while rollout AP moved only from 0.704 to 0.720 and fell with branch training.
On the standard set, path terms raised success by
3.1 points without branch training (C$-$A) and 2.2 with it (D$-$B), in
every seed, and cut collisions in both, all significantly. With another policy~\cite{g1dwaq2026}, they raised it by 4.2 and 3.9 points.
On mixed terrain, the predicted path's clearance from map cells over 0.4\,m
ordered candidates by collision correctly in 0.928 of pairs at least 0.25 apart, Cal.\ risk and Cal.\ risk+ in
0.871, and ours in 0.933, yet the hybrid, with clearance in place of learned collision risk, failed in
5.3\,\% of cluttered trials against our 0.2\,\% (Table~\ref{tab:budget}).
Branch training improved all three branch scores and %
raised success by 1.5 points without path terms (B$-$A) and 0.7 with them (D$-$C), where it also cut falls significantly.
Here our planner reached significantly more goals than Cal.\ risk+, with significantly fewer collisions and falls.
The second round on our own planner's branches raised success most in clutter and on climbs (+1.5 and +7.5 points). Branching only executed plans cut simulation twelvefold at similar success.

\subsection{Against the Baselines}
\label{sec:baselines_results}

\begin{figure}[t]
  \centering
  \includegraphics[width=\columnwidth]{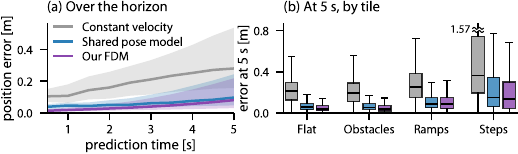}%
  \vspace{-10.5pt}%
  \caption{Position error comparison with constant velocity, which integrates the commands:
  (a)~median and quartiles over the horizon, (b)~at 5\,s, by tile.}%
  \label{fig:poseerror}
  \vspace{-13.4pt}%
\end{figure}

On the Walls\&Blocks set our planner reached 98.6\,\% of the goals with 0.5\,\% collisions and 0.2\,\% falls (Table~\ref{tab:budget}, Fig.~\ref{fig:rewards}). It reached significantly more goals than every baseline but the hybrid and Geometric (up/down). Horizon risk,
Interval risk and Geometric (up/down) collided significantly more often.
On the Cluttered set our planner reached 97.7\,\% of the goals and collided in 3 of 1,536 trials,
significantly more goals than every baseline, as on the Standard set. The closest, Geometric (up/down) at 93.6\,\%,
collided in 83. Over three training seeds each, ours led Cal.\ risk+ by 7.6 and Horizon risk by 7.8 points.
Pooled over all test sets (Fig.~\ref{fig:frontiers}a), every setting of the other four planners lies below
our frontier over $\lambda_{\mathrm{risk}}$.
On the Climbing set our planner reached 80.8\,\% of the goals, significantly more goals than six of the ten baselines (57.1-70.5\,\%). All of its 5.1\,\% falls came on blocks above 0.30\,m, the highest the policy was trained to climb, and up to that height it never failed. Above that height it still reached 71.4\,\% of the goals, where those six baselines reached only 38.1-56.4\,\% of them. Our FDM's median position error at 5\,s is 0.08\,m, against
0.28\,m for constant velocity (Fig.~\ref{fig:poseerror}).\looseness=-1%

\subsection{On the Real Robot}
\label{sec:realexp}

Indoors our planner reached 29 of 30 goals and outdoors 28 of 30 (Fig.~\ref{fig:realnav}, Tables~\ref{tab:realout} and~\ref{tab:real}). Cal.\ risk+ collided most, as its forecasts order nearby candidates by collision worse than a clearance check (Sec.~\ref{sec:ablation}), and on \texttt{ObstacleStairs} it reached no goal, falling in 4 trials, as its forecasts underrate the executed plans at step edges. The hybrid collided less often but still more than ours, since the clearance collision term does not see how far the walking body sways around the predicted path. Geometric, which keeps no margin for that sway, collided in 5 trials each on \texttt{ObstacleLowStep} and \texttt{NarrowStairs}, and timed out in all 10 trials in \texttt{NarrowMaze}, finding no path clear of its obstacle cells. Our path-conditioned failure terms kept the margin its walking needs. The FDM's median 5\,s position error was only 0.24\,m even in the forest and slope (Fig.~\ref{fig:robot}e, Fig.~\ref{fig:overview}e), against 1.54\,m for constant velocity. Our filter's median APE~\cite{grupp2017evo} on 14 walks was 10.7\,mm, against 14.8\,mm for LIKO~\cite{zhao2024liko} and 11.9\,mm for \mbox{HR2-KILO}~\cite{hrkilo}.

\section{Findings}
\label{sec:conclusion}

In this work, we presented a perceptive FDM with decision-aware learning and path-conditioned failure terms that
predicts humanoid trajectories with collision and fall probabilities. Decision branches showed that forecasters
calibrated on rollouts underrate the executed plans, even against alternatives with the same forecasts (H1). The
branch ranking, unlike rollout AP, tracked matched-risk navigation success (H2).
Path terms improved within-state ranking, cut collisions, and raised success under identical planning settings (H3), and decision-aware learning improved the forecasts on the executed plans.
We validate our framework in simulation and on a real Unitree G1, demonstrating reliable navigation with a blind policy.

\clearpage
\bibliographystyle{plainnat}
\bibliography{string-long,arxiv_5p/references}

\begin{thebibliography}{26}
\providecommand{\natexlab}[1]{#1}
\providecommand{\url}[1]{\texttt{#1}}
\expandafter\ifx\csname urlstyle\endcsname\relax
  \providecommand{\doi}[1]{doi: #1}\else
  \providecommand{\doi}{doi: \begingroup \urlstyle{rm}\Url}\fi

\bibitem[Calvert et~al.(2022)Calvert, Mishra, McCrory, Bertrand, Griffin, and Pratt]{calvert2022fast}
Duncan Calvert, Bhavyansh Mishra, Stephen McCrory, Sylvain Bertrand, Robert Griffin, and Jerry Pratt.
\newblock \href{https://doi.org/10.1109/HUMANOIDS53995.2022.10000120}{A fast, autonomous, bipedal walking behavior over rapid regions}.
\newblock In \emph{IEEE-RAS International Conference on Humanoid Robots (Humanoids)}, 2022.

\bibitem[Compton et~al.(2026)Compton, Olkin, Bena, and Ames]{compton2026romnav}
William~D. Compton, Zachary Olkin, Ryan Bena, and Aaron~D. Ames.
\newblock \href{https://arxiv.org/abs/2609.19272}{Learning safe humanoid navigation from reduced order models}.
\newblock arXiv:2609.19272, 2026.

\bibitem[Gao et~al.(2025)]{hrkilo}
Jixin Gao et~al.
\newblock \href{https://doi.org/10.1109/LRA.2025.3623002}{{HR$^{2}$-KILO}: A high-rate, robust, kinematic-inertial-{LiDAR} odometry for humanoid robots}.
\newblock \emph{{IEEE} Robot. and Automat. Lett.}, 2025.

\bibitem[Grupp(2017)]{grupp2017evo}
Michael Grupp.
\newblock evo: Python package for the evaluation of odometry and {SLAM}.
\newblock GitHub repository \mbox{MichaelGrupp}/\allowbreak\mbox{evo}, 2017.

\bibitem[Hartley et~al.(2020)Hartley, Ghaffari, Eustice, and Grizzle]{hartley2020contact}
Ross Hartley, Maani Ghaffari, Ryan~M. Eustice, and Jessy~W. Grizzle.
\newblock \href{https://doi.org/10.1177/0278364919894385}{Contact-aided invariant extended {Kalman} filtering for robot state estimation}.
\newblock \emph{Intl. J. of Robot. Research}, 2020.

\bibitem[Holm(1979)]{holm1979simple}
Sture Holm.
\newblock \href{https://www.jstor.org/stable/4615733}{A simple sequentially rejective multiple test procedure}.
\newblock \emph{Scandinavian Journal of Statistics}, 1979.

\bibitem[Kahn et~al.(2021)Kahn, Abbeel, and Levine]{kahn2021badgr}
Gregory Kahn, Pieter Abbeel, and Sergey Levine.
\newblock \href{https://doi.org/10.1109/LRA.2021.3057023}{{BADGR}: An autonomous self-supervised learning-based navigation system}.
\newblock \emph{{IEEE} Robot. and Automat. Lett.}, 2021.

\bibitem[Kim et~al.(2026{\natexlab{a}})Kim, Mesesan, Schuller, Lee, and Park]{kim2026gcs}
Hyunseok Kim, George Mesesan, Robert Schuller, Jinoh Lee, and Hae-Won Park.
\newblock \href{https://doi.org/10.1109/LRA.2026.3746865}{Humanoid footstep planning using graphs of convex sets}.
\newblock \emph{{IEEE} Robot. and Automat. Lett.}, 2026{\natexlab{a}}.

\bibitem[Kim et~al.(2026{\natexlab{b}})Kim, Han, Ravichandar, and Ha]{kim2024koopman}
Jeonghwan Kim, Yunhai Han, Harish Ravichandar, and Sehoon Ha.
\newblock \href{https://doi.org/10.1109/IROS61738.2026.11777240}{Safe navigation of bipedal robots via {Koopman} operator-based model predictive control}.
\newblock In \emph{Proc. {IEEE}/{RSJ} Intl. Conf. on Intell. Robots and Sys.}, 2026{\natexlab{b}}.

\bibitem[Kim et~al.(2022)Kim, Kim, and Hwangbo]{kim2022learning}
Yunho Kim, Chanyoung Kim, and Jemin Hwangbo.
\newblock \href{https://www.roboticsproceedings.org/rss18/p069.html}{Learning forward dynamics model and informed trajectory sampler for safe quadruped navigation}.
\newblock In \emph{Proc. Robot.: Science \& Sys. Conf.}, 2022.

\bibitem[{liuyufei-nubot}(2026)]{g1dwaq2026}
{liuyufei-nubot}.
\newblock {G1 DWAQ}: Blind stair climbing for {Unitree G1} humanoid robot.
\newblock GitHub repository liuyufei-nubot/\allowbreak G1DWAQ\_Lab, commit bebb0ea, checkpoint model\_9999, 2026.

\bibitem[Miki et~al.(2022)Miki, Wellhausen, Grandia, Jenelten, Homberger, and Hutter]{miki2022elevation}
Takahiro Miki, Lorenz Wellhausen, Ruben Grandia, Fabian Jenelten, Timon Homberger, and Marco Hutter.
\newblock \href{https://doi.org/10.1109/IROS47612.2022.9981507}{Elevation mapping for locomotion and navigation using {GPU}}.
\newblock In \emph{Proc. {IEEE}/{RSJ} Intl. Conf. on Intell. Robots and Sys.}, 2022.

\bibitem[Mishra et~al.(2024)Mishra, Calvert, Bertrand, Pratt, Sevil, and Griffin]{mishra2024efficient}
Bhavyansh Mishra, Duncan Calvert, Sylvain Bertrand, Jerry Pratt, Hakki~Erhan Sevil, and Robert Griffin.
\newblock \href{https://doi.org/10.1109/ICRA57147.2024.10610879}{Efficient terrain map using planar regions for footstep planning on humanoid robots}.
\newblock In \emph{Proc. {IEEE} Intl. Conf. on Robot. and Automat.}, 2024.

\bibitem[Mittal et~al.(2023)]{mittal2023orbit}
Mayank Mittal et~al.
\newblock \href{https://doi.org/10.1109/LRA.2023.3270034}{Orbit: A unified simulation framework for interactive robot learning environments}.
\newblock \emph{{IEEE} Robot. and Automat. Lett.}, 2023.

\bibitem[Nahrendra et~al.(2023)Nahrendra, Yu, and Myung]{nahrendra2023dreamwaq}
I~Made~Aswin Nahrendra, Byeongho Yu, and Hyun Myung.
\newblock \href{https://doi.org/10.1109/ICRA48891.2023.10161144}{{DreamWaQ}: Learning robust quadrupedal locomotion with implicit terrain imagination via deep reinforcement learning}.
\newblock In \emph{Proc. {IEEE} Intl. Conf. on Robot. and Automat.}, 2023.

\bibitem[Ng and Jordan(2000)]{ng2000pegasus}
Andrew~Y. Ng and Michael~I. Jordan.
\newblock \href{https://arxiv.org/abs/1301.3878}{{PEGASUS}: A policy search method for large {MDPs} and {POMDPs}}.
\newblock In \emph{Proc. Uncertainty in AI}, 2000.

\bibitem[Platt(2000)]{platt2000probabilistic}
John~C. Platt.
\newblock \href{https://doi.org/10.7551/mitpress/1113.003.0008}{Probabilities for {SV} machines}.
\newblock In \emph{Advances in Large-Margin Classifiers}. MIT Press, 2000.

\bibitem[Roth et~al.(2025)Roth, Frey, Cadena, and Hutter]{roth2025learned}
Pascal Roth, Jonas Frey, Cesar Cadena, and Marco Hutter.
\newblock \href{https://www.roboticsproceedings.org/rss21/p001.html}{Learned perceptive forward dynamics model for safe and platform-aware robotic navigation}.
\newblock In \emph{Proc. Robot.: Science \& Sys. Conf.}, 2025.

\bibitem[Seo et~al.(2025)Seo, Sferrazza, Chen, Shi, Duan, and Abbeel]{seo2025learning}
Younggyo Seo, Carmelo Sferrazza, Juyue Chen, Guanya Shi, Rocky Duan, and Pieter Abbeel.
\newblock \href{https://arxiv.org/abs/2512.01996}{Learning sim-to-real humanoid locomotion in 15 minutes}.
\newblock arXiv:2512.01996, 2025.

\bibitem[Smith and Winkler(2006)]{smith2006optimizer}
James~E. Smith and Robert~L. Winkler.
\newblock \href{https://doi.org/10.1287/mnsc.1050.0451}{The optimizer's curse: Skepticism and postdecision surprise in decision analysis}.
\newblock \emph{Management Science}, 2006.

\bibitem[Spearman(1904)]{spearman1904proof}
C.~Spearman.
\newblock \href{https://doi.org/10.2307/1412159}{The proof and measurement of association between two things}.
\newblock \emph{The American Journal of Psychology}, 1904.

\bibitem[Wang and Tonneau(2026)]{wang2026cassr}
Jiayi Wang and Steve Tonneau.
\newblock \href{https://doi.org/10.1109/ICRA57385.2026.11696299}{{CASSR}: Continuous {A-Star} search through reachability for real time footstep planning}.
\newblock In \emph{Proc. {IEEE} Intl. Conf. on Robot. and Automat.}, 2026.

\bibitem[Williams et~al.(2017)]{williams2017information}
Grady Williams et~al.
\newblock \href{https://doi.org/10.1109/ICRA.2017.7989202}{Information theoretic {MPC} for model-based reinforcement learning}.
\newblock In \emph{Proc. {IEEE} Intl. Conf. on Robot. and Automat.}, 2017.

\bibitem[Yang et~al.(2025)Yang, Werner, Cosner, Fridovich-Keil, Culbertson, and Ames]{yang2025shield}
Lizhi Yang, Blake Werner, Ryan~K. Cosner, David Fridovich-Keil, Preston Culbertson, and Aaron~D. Ames.
\newblock \href{https://doi.org/10.1109/IROS60139.2025.11247065}{{SHIELD}: Safety on humanoids via {CBFs} in expectation on learned dynamics}.
\newblock In \emph{Proc. {IEEE}/{RSJ} Intl. Conf. on Intell. Robots and Sys.}, 2025.

\bibitem[Yoon et~al.(2026)Yoon, Zhu, Lu, Gan, and Zhao]{yoon2026statenav}
Ziwon Yoon, Lawrence~Y. Zhu, Jingxi Lu, Lu~Gan, and Ye~Zhao.
\newblock \href{https://doi.org/10.1109/LRA.2025.3648502}{{STATE-NAV}: Stability-aware traversability estimation for bipedal navigation on rough terrain}.
\newblock \emph{{IEEE} Robot. and Automat. Lett.}, 2026.

\bibitem[Zhao et~al.(2024)]{zhao2024liko}
Qingrui Zhao et~al.
\newblock \href{https://doi.org/10.1109/ICRA57147.2024.10610222}{{LIKO}: {LiDAR}, inertial, and kinematic odometry for bipedal robots}.
\newblock In \emph{Proc. {IEEE} Intl. Conf. on Robot. and Automat.}, 2024.

\end{thebibliography}
\end{document}